\documentclass[letterpaper]{article} % DO NOT CHANGE THIS
\usepackage{aaai2027}  % DO NOT CHANGE THIS
\usepackage[hyphens]{url}  % DO NOT CHANGE THIS
\usepackage{graphicx} % DO NOT CHANGE THIS
\usepackage{natbib}  % DO NOT CHANGE THIS AND DO NOT ADD ANY OPTIONS TO IT
\usepackage{caption} % DO NOT CHANGE THIS AND DO NOT ADD ANY OPTIONS TO IT
\usepackage{algorithm}
\usepackage{algorithmic}

\usepackage{booktabs}

\usepackage{amsmath}
\usepackage{amssymb}
\usepackage{amsfonts}
\usepackage{amsthm}
\usepackage{multirow}

\newtheorem{assumption}{Assumption}
\newtheorem{lemma}{Lemma}
\newtheorem{theorem}{Theorem}
\newtheorem{corollary}{Corollary}
\newtheorem{remark}{Remark}
\title{DP-ZAO: Differentially Private Zeroth-Order Adaptive Optimization for Fine-Tuning LLMs}
\author{
    Yujie Ying\textsuperscript{\rm 1}\equalcontrib,
    Feiran You\textsuperscript{\rm 2}\equalcontrib,
    Kang Wei\textsuperscript{\rm 1}\corresponding,
    Yiyang Ni\textsuperscript{\rm 3},
    Hongyang Du\textsuperscript{\rm 2},
    Jun Li\textsuperscript{\rm 4},
    Shi Jin\textsuperscript{\rm 4}
}
\affiliations{
    \textsuperscript{\rm 1}School of Cyber Science and Engineering,
    Southeast University\\
    \textsuperscript{\rm 2}Department of Electrical and Computer Engineering,
    The University of Hong Kong\\
    \textsuperscript{\rm 3}School of Computer Engineering,
    Jiangsu Second Normal University\\
    \textsuperscript{\rm 4}School of Information Science and Engineering,
Southeast University\\
   yyjzhere@gmail.com, youfr@hku.hk, kang.wei@seu.edu.cn,
    niyy@jssnu.edu.cn,\\
    duhy@hku.hk, jun.li@seu.edu.cn, jinshi@seu.edu.cn
}
\begin{document}

\maketitle

\begin{abstract}
Differentially private zeroth-order optimization (DPZO) has emerged as a promising approach to fine-tuning large language models (LLMs), which replaces the exact first-order gradients relying on back-propagation with its random zeroth-order approximations, thereby substantially reducing memory consumption.
However, DPZO suffers from utility degradation due to the inaccurate gradients from ZO estimation and accumulated noise from DP.
In this paper, we propose DP-ZAO, a differentially private zeroth-order adaptive optimization method aimed at improving the precision of estimated gradients.
Our proposed DP-ZAO is built upon three main components, i.e., variance-reduced layer-wise gradient estimation, private multi-directional aggregation and lazy refined adaptive moment updates.
We theoretically prove that DP-ZAO can achieve a tighter upper bound than the prior DPZO methods and better model utility under the same privacy constraints.
Experiments across multiple model families and tasks show that DP-ZAO significantly outperforms state-of-the-art (SOTA) baselines with larger gains under stringent privacy budgets.
\end{abstract}

\section{Introduction}

Large language models (LLMs) such as BERT and GPT-3 have achieved
remarkable success in various natural language processing and text
generation tasks \citep{devlin2019bert,brown2020language}. Fine-tuning pre-trained LLMs on domain-specific datasets is a critical process for enhancing their performance in downstream applications \citep{sun2019}. 
However, practical fine-tuning methods face two major challenges: the substantial memory consumption of gradient-based optimizers and the risk of leaking sensitive information within fine-tuning datasets \citep{zhang2024dpzero}.

Differential Privacy (DP) has become a widely adopted framework for
privacy-preserving model training
\citep{dwork2006calibrating,dwork2014algorithmic},
and it has also been extended to deep learning and LLM scenarios
\citep{abadi2016deep,li2022large,yu2024differentially}. 
Its central idea is to limit the influence of each training record through clipping and calibrated noise injection. 
Nevertheless, conventional differentially private stochastic gradient descent (DP-SGD) is difficult to scale to LLMs, as it requires per-sample gradient computation and clipping, resulting in substantial computational and memory overhead \citep{abadi2016deep,yu2024differentially}. 
Parameter-efficient approaches, including DP-LoRA \citep{li2022large} and DP-Prefix Tuning \citep{yu2024differentially}, alleviate part of this overhead by optimizing only a subset of model parameters, but they still rely on backpropagation. 
This motivates an alternative direction for scalable private fine-tuning: replacing gradient-based optimization with methods that avoid explicit gradient computation while remaining compatible with privacy-preserving mechanisms.

Zeroth-order (ZO) optimization naturally fits this direction, as it
estimates update directions using only function evaluations
\citep{spall1992multivariate,duchi2015optimal}
and eliminates the need for backpropagation. 
The Memory-Efficient Zeroth-Order Optimizer (MeZO) \citep{malladi2023fine}, for example, replaced backpropagation with two forward evaluations along a random direction and achieved a memory footprint close to that of inference, enabling the fine-tuning of models with up to 30 billion parameters on a single A100 GPU. Subsequent studies have explored sparse and subspace-based ZO optimization, including Sparse MeZO \citep{wang2025sparse} and SubZero \citep{yu2025zeroth}, as well as adaptive ZO methods such as ZO-AdaMM \citep{chen2019zo} and R-AdaZO \citep{shu2025refining}.

Recent studies have combined DP with ZO optimization to provide
memory-efficient private fine-tuning \citep{tang2024private,zhang2024dpzero, liu2024differentially,bao2025unlocking}. 
DPZero \citep{zhang2024dpzero} was built on two key insights: 
First, a ZO gradient estimate can be decomposed into a direction and a magnitude. Since the ZO perturbation direction $u_t$ is independent of the private data, only the scalar finite-difference term needs to be clipped and perturbed with noise. Second, the practical finite-difference coefficient is much smaller than its worst-case bound, enabling a nearly dimension-independent clipping threshold. Under a low effective-rank assumption, DPZero achieves logarithmic dimension dependence with strong memory efficiency and competitive performance.

Building on DPZero, DP-AggZO \citep{bao2025unlocking} identified clipping-induced bias as a major performance bottleneck in existing DP-ZO methods, and reduced clipping error by aggregating several independent ZO estimates. Liu et al. introduced DP-ZOSO and DP-ZOPO, which employ stage-wise scheduling and ZO parameter pruning to stabilize the fine-tuning trajectory \citep{liu2024differentially}. Despite this progress, under stringent privacy requirements, ZO gradient estimates can still be severely corrupted by privacy noise, substantially degrading the effectiveness of optimizers. Li et al. showed that preconditioning with non-sensitive side information can help recover the benefits of adaptive optimization \citep{li2022private}. Similarly, PAZO demonstrated that public data can guide ZO gradient estimation and improve performance under strict privacy constraints \citep{gong2025private}.

However, directly applying adaptive optimizers remains problematic. Existing methods such as ZO-AdaMM and R-AdaZO use first- and second-moment estimates to stabilize ZO updates and reduce estimation variance \citep{chen2019zo,shu2025refining}. Directly squaring a noisy estimate in the second-moment update may inflate the adaptive denominator and produce overly small update steps, especially under stringent privacy budgets \citep{li2022private}. These challenges motivate a noise-aware adaptive mechanism.

To address these issues, we propose a differentially private ZO adaptive optimization algorithm (DP-ZAO) designed for efficient fine-tuning of LLMs.
Our contributions are as follows:

\begin{itemize}
\item We propose DP-ZAO, a differentially private ZO adaptive optimization algorithm to achieve a better privacy-utility trade-off, via integrating multi-direction estimation, variance-reduced layer-wise updates, and lazy adaptive moment accumulation.
\item We establish rigorous theoretical guarantees for DP-ZAO by deriving a convergence upper bound under differential privacy constraints.
The theoretical results reveal that DP-ZAO can achieve a tighter upper bound than the prior DPZO methods. 
\item We conduct extensive experiments across multiple NLP tasks and model families. The results show that DP-ZAO provides a better privacy--utility trade-off than DPZero and DP-AggZO under different privacy budgets while retaining the memory efficiency of ZO fine-tuning.
\end{itemize}

\section{Preliminaries}

\subsection{ZO Gradient Estimation}
Let $D=\{x_1,\ldots,x_n\}$ be the training dataset, where $n=|D|$ is the total number of training records. We consider the empirical optimization problem used in 
the theoretical analysis:
$\min_{\theta\in\mathbb{R}^{d}}F(\theta)
\triangleq \frac{1}{n}\sum_{i=1}^{n}f(\theta;x_i)$,
where $\theta\in\mathbb{R}^{d}$ is the $d$-dimensional 
model parameter vector, $x_i$ is the training record, 
$f(\cdot)$ is the loss function and $F(\cdot)$ is the 
objective function.

In ZO optimization, the true gradient $\nabla F(\theta)$ is inaccessible. Instead, it is estimated using only forward passes, which is highly memory-efficient. To improve estimation precision and stability, we adopt the two-point
symmetric difference with $K$ independent ZO perturbation directions $u_k$
\citep{spall1992multivariate,duchi2015optimal}:
\begin{equation}
    \hat g = \frac{1}{K} \sum_{k=1}^{K}
    \frac{F(\theta + \lambda u_k) - F(\theta - \lambda u_k)}{2\lambda}u_k,
\end{equation}
where $\hat g$ is the ZO gradient estimate, $\lambda > 0$ is the smoothing parameter, $K$ is the number of perturbation directions, and $u_k \sim \mathcal{N}(0, I_{d})$ are independent standard Gaussian ZO perturbation directions.

\subsection{Differential Privacy}

To mitigate the risk of sensitive data exposure, we employ a randomized mechanism $\mathcal{M}$ that satisfies $(\varepsilon_{\mathrm{priv}},\delta)$-DP~\citep{dwork2006calibrating}. 
We adopt a padded add/remove adjacency relation: two datasets $D$ and $D'$ are neighboring, denoted by $D\sim D'$, if they differ by the presence or absence of one record. Then, for any measurable set $S\subseteq\operatorname{Range}(\mathcal M)$,

\begin{equation}
    \Pr\!\left[\mathcal{M}(D)\in S\right]\leq e^{\varepsilon_{\mathrm{priv}}}\Pr\!\left[\mathcal{M}(D')\in S\right]+\delta,
\end{equation}
where $\varepsilon_{\mathrm{priv}}$ is the privacy budget, and $\delta$ is the failure probability. Smaller values of $\varepsilon_{\mathrm{priv}}$ and $\delta$ correspond to stronger privacy guarantees.

The amount of Gaussian noise required by a private mechanism depends on the sensitivity of the released query. For a query $q(D)$, its $\ell_2$-sensitivity is defined as $\Delta_2(q)=\sup_{D\sim D'}\left\|q(D)-q(D')\right\|$.
The Gaussian mechanism releases
$\mathcal{M}(D)=q(D)+\mathcal{N}(0,\sigma_m^2
\Delta_2^2(q)I)$,
where $\sigma_m$ is the noise multiplier and $\mathbf{I}_d$ is the $d$-dimensional identity matrix.

\section{Methodology}

To address the instability of private ZO optimization caused by multi-source disturbances, we propose DP-ZAO, as summarized in Algorithm~\ref{alg:dp_adazo}. DP-ZAO integrates three complementary designs: variance-reduced layer-wise ZO estimation, private multi-direction aggregation, and lazy refined adaptive moment updates. Randomized layer selection restricts each iteration to a lower-dimensional parameter subspace, multi-direction aggregation improves the stability of the private ZO gradient estimator, and refined adaptive moments reduce the direct influence of instantaneous estimation and Gaussian noise on adaptive updates.

\begin{algorithm}[tb]
\caption{DP-ZAO}
\label{alg:dp_adazo}
\textbf{Input}: $\theta_0$, $M_0=0$, $V_0=0$, $\eta$, $\lambda$, $\beta_1,\beta_2$, batch size $b$, number of perturbation directions $K$, clipping threshold $C$, noise multiplier $\sigma_m$, constant $\zeta$, number of iterations $T$, layer set $\mathcal L$ with $N_{\mathrm{lay}}=|\mathcal L|$, active-layer number $m$.
\begin{algorithmic}[1]
\FOR{$t=0$ to $T-1$}
    \STATE Sample $\mathcal I_t\subseteq[n]$ uniformly without replacement with $|\mathcal I_t|=b$.
    \STATE Sample $\mathcal S_t$ uniformly from $\{S\subseteq\mathcal L:|S|=m\}$ and set
    $P_t=\operatorname{Diag}(\mathbf 1_{1\in\mathcal S_t}I_{d_1},\ldots,\mathbf 1_{N_{\mathrm{lay}}\in\mathcal S_t}I_{d_{N_{\mathrm{lay}}}})$.
    \FOR{$k=1$ to $K$}
        \STATE Sample $w_{t,k}\sim\mathcal N(0,I_d)$ and set $u_{t,k}=P_tw_{t,k}$.
        \STATE Compute $\theta_{t,k}^{+}$, $\theta_{t,k}^{-}$ by performing \eqref{equ:perturbed_model1}.
        \FOR{$i\in\mathcal I_t$}
            \STATE  Compute $\delta_{t,k}(x_i)$ by performing \eqref{equ:directional_finite_difference}.
        \ENDFOR
    \ENDFOR
    \FOR{$i\in\mathcal I_t$}
        \STATE Compute $\widetilde{\boldsymbol{\Delta}}_t(x_i)$ by performing \eqref{equ:coefficient_vector} and \eqref{equ:clipped_coefficient_vector}.
    \ENDFOR
    \STATE Sample $z_t\sim\mathcal N(0,\sigma_m^2C^2I_K)$.
    \STATE Update the model by performing \eqref{equ:aggregated_directional_vector}-\eqref{equ:model_update}.
\ENDFOR
\STATE \textbf{return} $\theta_T$.
\end{algorithmic}
\end{algorithm}

\subsection {Variance-Reduced Layer-Wise ZO Estimation}

ZO gradient estimation in the full parameter space of an LLM may suffer from large directional variance due to the extremely high dimensionality of the optimization space. 
DP-ZAO therefore performs each iteration within a randomly selected layer-wise subspace.

Let the model be partitioned into $N_{\mathrm{lay}}$ parameter groups (e.g., Transformer layers), indexed by the set $\mathcal L = \{1,2,\dots,N_{\mathrm{lay}}\}$. Each layer $l\in\mathcal L$ contains $d_l$ parameters.  
At each iteration $t$, we uniformly sample a subset $\mathcal S_t \subseteq \mathcal L$ of size $m$ (i.e., $|\mathcal S_t|=m$), and only update the parameters belonging to these selected layers.
Define the active-layer projection matrix as
\begin{equation}
P_t=\operatorname{Diag}\left(
\mathbf 1_{1\in\mathcal S_t}I_{d_1},
\ldots,
\mathbf 1_{N_{\mathrm{lay}}\in\mathcal S_t}I_{d_{N_{\mathrm{lay}}}}
\right),
\end{equation}
where $\mathbf 1_{l\in\mathcal S_t}$ equals $1$ if $l\in\mathcal S_t$ and $0$ otherwise, and $I_{d_l}$ is the $d_l\times d_l$ identity matrix.  
For each ZO perturbation direction, we sample a standard Gaussian vector $w_{t,k}\sim\mathcal N(0,I_d)$, and project it onto the active layers as $u_{t,k}=P_tw_{t,k}$. The two perturbed model parameters are then given by
\begin{equation}
\theta_{t,k}^{+}=\theta_t+\lambda u_{t,k}, \quad \theta_{t,k}^{-}=\theta_t-\lambda u_{t,k}.
\label{equ:perturbed_model1}
\end{equation}
For each training record $x_i$ in the current mini-batch $\mathcal I_t$, the directional finite difference is computed by
\begin{equation}
\delta_{t,k}(x_i)=\frac{f(\theta_{t,k}^{+};x_i)-f(\theta_{t,k}^{-};x_i)}{2\lambda}.
\label{equ:directional_finite_difference}
\end{equation}

Our design confines both perturbation and parameter optimization to the currently activated layers. Unlike methods that permanently freeze a predefined subset of parameters, DP-ZAO resamples the active layers across iterations, allowing different parts of the model to participate in optimization over the entire training process. Since both layer sampling and ZO perturbation-direction generation are independent of the private training records, these operations introduce no additional privacy cost.
\subsection{Private Multi-Directional Aggregation}
A single ZO perturbation direction may provide an inaccurate approximation of the local descent direction. Inspired by DP-AggZO, DP-ZAO samples $K$ independent ZO perturbation directions and jointly aggregates their directional measurements before reconstructing the high-dimensional private ZO gradient estimator.

For each training record $x_i$, the $K$ directional finite differences are collected into a per-record directional coefficient vector:

\begin{equation}
\boldsymbol{\Delta}_t(x_i)=\frac{1}{K}[\delta_{t,1}(x_i),\ldots,\delta_{t,K}(x_i)]^\top.
\label{equ:coefficient_vector}
\end{equation}
DP-ZAO applies $\ell_2$ clipping with clipping threshold $C$ directly to this low-dimensional per-record directional coefficient vector rather than the high-dimensional gradient. The clipped per-record directional coefficient vector is defined as

\begin{equation}
\widetilde{\boldsymbol{\Delta}}_t(x_i)=\boldsymbol{\Delta}_t(x_i)\cdot \min\{1,C/\|\boldsymbol{\Delta}_t(x_i)\|\}.
\label{equ:clipped_coefficient_vector}
\end{equation}
We then aggregate $\widetilde{\boldsymbol{\Delta}}_t(x_i)$ over the mini-batch and add Gaussian noise $z_t\sim\mathcal N(0,\sigma_m^2C^2I_K)$ to obtain the private aggregated directional coefficients:
\begin{equation}
Y_t=\sum_{i\in\mathcal I_t}\widetilde{\boldsymbol{\Delta}}_t(x_i)+z_t.
\label{equ:aggregated_directional_vector}
\end{equation}
Finally, $\hat g_t$ is reconstructed by combining $Y_{t,k}$ with its corresponding perturbation direction $u_{t,k}$:
\begin{equation}
\hat g_t=\frac{1}{b}\sum_{k=1}^{K}Y_{t,k}u_{t,k}.
\end{equation}

In summary, we separate the data-dependent directional coefficients from the data-independent ZO perturbation directions. We enforce DP on the clipped per-record coefficients prior to gradient reconstruction, rendering all further operations post-processing. Moreover, aggregating multiple perturbation directions provides richer local directional information and reduces the instability caused by random ZO perturbations.

\subsection{Lazy Refined Adaptive Moment Updates}

Although multi-direction aggregation improves gradient estimation, the private ZO gradient estimator $\hat g_t$ still contains directional sampling error, clipping distortion, and Gaussian noise. Directly applying conventional adaptive moment estimation may amplify these effects because the instantaneous noisy gradient is squared when constructing the second-moment accumulator.

 DP-ZAO first maintains an exponential moving average of the private ZO gradient. The first-moment accumulator is updated by

\begin{equation}
M_{t+1}=M_t+P_t((1-\beta_1)(\hat g_t-M_t)),
\end{equation}
where $M_t$ is the first-moment accumulator and  $\beta_1$ is the first-moment decay factor.
Then, we construct the second-moment accumulator from the smoothed first-moment accumulator instead of directly using $\hat g_t^{\odot2}$, expressed as
\begin{equation}
V_{t+1}=V_t+P_t((1-\beta_2)(M_{t+1}^{\odot2}-V_t)),
\end{equation}
where $V_t$ is the second-moment accumulator, $\beta_2$ is the second-moment decay factor, and $\odot$ denotes the element-wise square.
We can observe that $M_{t+1}$ smooths short-term fluctuations in $\hat g_t$ before the element-wise square is computed, making $V_{t+1}$ less sensitive to individual large noise realizations and unstable zeroth-order estimates. 
Based on the refined moments, the parameters are updated as:

\begin{equation}
\theta_{t+1}=\theta_t-\eta P_t\left(\frac{M_{t+1}}{\sqrt{V_{t+1}}+\zeta}\right),
\label{equ:model_update}
\end{equation}
where $\eta$ is the learning rate and $\zeta>0$ is a small constant to prevent division by zero.

Since $P_t$ is applied to both moment updates and the parameter update, only the accumulators and parameters of the currently active layers are refreshed, while those of inactive layers remain unchanged. We refer to this as a \emph{lazy moment update}. This design is crucial for layer-wise optimization; without it, standard global exponential decay would shrink the moments of inactive layers even when no gradient information is observed.

Overall, DP-ZAO integrates layer-wise updates, multi-direction aggregation, and lazy adaptive moments to reduce the per-iteration search space, enhance gradient robustness, and prevent noise from dominating the learning rate. Together, these designs improve stability and utility while preserving the memory efficiency of ZO fine-tuning.

\section{Theoretical Analysis}

\subsection{Setup and Assumptions}

At every iteration, the mini-batch and the $m$ active layers are uniformly sampled. 
Each layer is activated with probability $\rho=m/N_{\mathrm{lay}}$, and $d_m$ denotes the maximum active-subspace dimension. The projection identities used below are collected in Appendix A.1. Let $\mathcal F_t$ be the history available at the beginning of iteration $t$.

\begin{assumption}[Regularity]
\label{ass:v7_regularity}
For every training record $x$, $f(\cdot;x)$ is differentiable and $L_f$-smooth. Assume $F(\theta)\ge F_*>-\infty$ and $|f(\theta;x)|\le B$ for some $B>0$ and all $\theta$ and $x\in D$. Then $\|\nabla F(\theta)\|\le G$ for some $G>0$; see Appendix A.2.
\end{assumption}

\begin{assumption}[Finite-population function-value variance]
\label{ass:v7_function_variance}
There exists $\sigma_f^2<\infty$ such that, for every $\theta$,
\begin{equation}
\label{eq:v7_function_variance}
\frac1n\sum_{i=1}^n\left(f(\theta;x_i)-F(\theta)\right)^2\le\sigma_f^2.
\end{equation}
\end{assumption}

\subsection{Layer-Wise Reduction in Clipping Propensity}

The main benefit of layer-wise perturbation is that each ZO perturbation direction is restricted to a lower-dimensional active subspace. This reduces the scale of the per-record directional coefficient vector and, consequently, its probability of being clipped.

\begin{lemma}[Layer-wise clipping propensity]
\label{lem:v7_coefficient_scale}
Under Assumption~\ref{ass:v7_regularity}, for every training record $x$, iteration $t$, and clipping threshold $C>0$,
\begin{equation}
\label{eq:v7_clip_probability}
\mathbb P\!\left(
\|\boldsymbol\Delta_t(x)\|>C
\mid\mathcal F_t
\right)
\le
\frac{\rho}{KC^2}
\left[
2G^2+
\frac{L_f^2\lambda^2}{2}d(d_m+2)
\right].
\end{equation}
\end{lemma}

The proof first bounds the second moment of $\boldsymbol\Delta_t(x)$ and then applies Markov's inequality; the complete derivation is provided in Appendix A.3. Compared with full-space perturbation, corresponding to $\rho=1$ and $d_m=d$, layer-wise perturbation yields a smaller upper bound on the probability that the per-record directional coefficient vector exceeds a fixed clipping threshold. Therefore, for the same practical choice of $C$, layer-wise perturbation can incur less clipping distortion. Equivalently, it can support a smaller tuned clipping threshold at a comparable clipping level, which can further reduce the absolute Gaussian noise $\sigma_m C$.

\subsection{Privacy Guarantee}

By the adjacency definition above and clipping at threshold $C$, the coefficient sum has $\ell_2$-sensitivity at most $C$. Thus, adding Gaussian noise with covariance $\sigma_m^2C^2I_K$ yields the following guarantee; see Appendix A.4 for the complete RDP accounting.

\begin{theorem}[Privacy guarantee]
\label{thm:v7_privacy}
For any data-independent choices of $m$ and $C>0$, and any fixed batch size $1\le b\le n$, Algorithm~\ref{alg:dp_adazo} is $(\varepsilon_{\mathrm{priv}},\delta)$-DP whenever
\begin{equation}
\label{eq:v7_noise_explicit}
\sigma_m\ge
\sqrt{\frac{T}{2}}\,
\frac{
\sqrt{\log(1/\delta)+\varepsilon_{\mathrm{priv}}}
+\sqrt{\log(1/\delta)}
}{
\varepsilon_{\mathrm{priv}}
}.
\end{equation}
\end{theorem}

The privacy accountant itself does not depend on the number of active layers. The theoretical advantage of randomized layer-wise optimization instead arises from its effect on the estimation and clipping errors of the private ZO gradient estimator.

\subsection{Oracle Error and Lazy Moment Tracking}

We first quantify the error of the private ZO gradient estimator $\hat g_t$ relative to the projected true gradient $P_t\nabla F(\theta_t)$. This error arises from ZO perturbation-direction estimation, finite-difference smoothing, mini-batch sampling, clipping, and Gaussian noise. We collect these contributions into the activation-normalized oracle error $\mathcal E_{m,C}^2$.

\begin{lemma}[Private ZO gradient estimator]
\label{lem:v7_oracle}
Under Assumptions~\ref{ass:v7_regularity}--\ref{ass:v7_function_variance},
\begin{equation}
\label{eq:v7_oracle_mse}
\mathbb E\!\left[
\left\|
\hat g_t-P_t\nabla F(\theta_t)
\right\|^2
\mid\mathcal F_t
\right]
\le
\rho\mathcal E_{m,C}^2,
\end{equation}
where 
\begin{equation}
\label{eq:v7_oracle_error_level}
\begin{aligned}
\mathcal E_{m,C}^2
\triangleq{}&
\frac{2B^2}{\lambda^2KC}
\sqrt{
 d(Kd_m+2)
 \left[
 2G^2+
 \frac{L_f^2\lambda^2}{2}d(d_m+2)
 \right]
}
\\
&+\frac{dK\sigma_m^2C^2}{b^2}
+
L_f^2\lambda^2d
\left[
\frac{(d_m+2)(d_m+4)}{K}+2
\right]
\\
&+\frac{4(d_m+2)G^2}{K}
+
\frac{2d(n-b)\sigma_f^2}{b(n-1)\lambda^2}.
\end{aligned}
\end{equation}
\end{lemma}

Lemma~\ref{lem:v7_oracle} characterizes the estimation advantage of layer-wise optimization. However, reducing the maximum active-subspace dimension also means that each parameter is updated less frequently. To capture this effect together with the behavior of the lazy first-moment accumulator, define
\begin{equation}
\label{eq:v7_Rdef}
\mathcal R_{T,\rho}^{(m)}
\triangleq
\frac1{\rho T}\sum_{t=0}^{T-1}
\mathbb E\!\left[
\left\|P_t\bigl(M_{t+1}-\nabla F(\theta_t)\bigr)\right\|^2
\right].
\end{equation}

\begin{lemma}[Lazy first-moment tracking]
\label{lem:v7_active_error}
Under the assumptions above,
\begin{equation}
\label{eq:v7_R_bound}
\begin{aligned}
\mathcal R_{T,\rho}^{(m)}
\le{}&
\frac{8\beta_1^2\|\nabla F(\theta_0)\|^2}
{T\rho(1-\beta_1^2)}
+
\frac{16\beta_1^2L_f^2\eta^2d}
{\rho(1-\beta_1^2)^2(1-\beta_2)}
\\
&+
\frac{4\beta_1^2L_f^2\eta^2\rho d}
{1-\beta_2}
+
4\mathcal E_{m,C}^2.
\end{aligned}
\end{equation}
\end{lemma}

Equation~\eqref{eq:v7_R_bound} exposes the central trade-off introduced by layer-wise optimization. A smaller activation probability $\rho$ reduces the maximum active-subspace dimension $d_m$ and therefore improves the dimension-dependent components of the oracle error, but it also slows full-space coverage through terms proportional to $1/\rho$. The active-layer number $m$ should therefore balance per-iteration estimation quality against the frequency with which the complete parameter space is updated.

The remaining second-moment accumulator and normalized-descent relations required to convert the tracking error into a stationarity guarantee are technical intermediate results and are provided in Appendix A.8.

\subsection{Main Convergence Result}

We now combine the oracle-error bound and the tracking-error analysis to obtain the finite-time convergence guarantee of DP-ZAO.

\begin{theorem}[Finite-time stationarity]
\label{thm:v7_convergence}
Suppose Assumptions~\ref{ass:v7_regularity}--\ref{ass:v7_function_variance} hold, $M_0=V_0=0$, $1\le m\le N_{\mathrm{lay}}$, $C>0$, $\eta>0$, $\zeta>0$, and $0\le\beta_1,\beta_2<1$. Then DP-ZAO satisfies
\begin{equation}
\label{eq:v7_main_bound}
\begin{aligned}
&
\frac1T
\sum_{t=0}^{T-1}
\mathbb E\|\nabla F(\theta_t)\|
\\
&\le
\left[
 d\zeta+
 \sqrt{
 2d\left(
 G^2+\mathcal R_{T,\rho}^{(m)}
 \right)
 }
\right]^{1/2}
\\
&\quad\times
\left[
\frac{2(F(\theta_0)-F_*)}{\eta\rho T}
+
\frac{\mathcal R_{T,\rho}^{(m)}}{\zeta}
+
\frac{L_f\eta d}{1-\beta_2}
\right]^{1/2},
\end{aligned}
\end{equation}
where $\mathcal R_{T,\rho}^{(m)}$ is the normalized tracking error of the first-moment accumulator defined in Lemma~\ref{lem:v7_active_error}.
\end{theorem}

\begin{remark}
Theorem~\ref{thm:v7_convergence} makes the coverage--estimation trade-off explicit. Decreasing the activation probability $\rho$ slows full-space optimization through the factor $1/(\rho T)$ and the tracking terms in \eqref{eq:v7_R_bound}, while the resulting reduction in maximum active-subspace dimension $d_m$ improves the directional and clipping components of the oracle error. 
\end{remark}

\begin{corollary}[Optimization rate]
\label{cor:v7_rate}
Suppose the conditions of Theorem~\ref{thm:v7_convergence} hold. By choosing $T^*=\Theta\bigl(n^{4/3}d^{-2}\bigr)$, $K=\Theta(d_m\sqrt{T^*})$, $\lambda^2=\Theta(d^{-2})$, $\eta=\Theta\bigl((dT^*)^{-1/2}\bigr)$,  $\zeta=\Theta(d^{-1/2})$ and $b=n$, with the remaining hyperparameters chosen as in Appendix A.11, DP-ZAO satisfies
$\frac{1}{T^*}\sum_{t=0}^{T^*-1}\mathbb E\|\nabla F(\theta_t)\|=O\!\left(\sqrt d\,(T^*)^{-1/4}\right)$.
Here, $\Theta(\cdot)$ denotes asymptotic exact order, and $T^*$ denotes the privacy-optimal number of iterations. Therefore, under a fixed total privacy budget, DP-ZAO attains the optimization order $O\!\left(\sqrt d\,T^{-1/4}\right)$.

\end{corollary}
\begin{remark}
Corollary 1 highlights two core advantages of DP-ZAO: layer-wise perturbation reduces the dimension-dependent estimation and clipping errors, while lazy refined moments control the propagation of private oracle errors and prevent instantaneous ZO and Gaussian noise from dominating adaptive scaling. These properties improve optimization stability under fixed privacy budgets, attaining a tighter upper bound than DP-AggZO.    
\end{remark}

\section{Experiments}

\subsection{Setup}

We evaluate DP-ZAO across different model architectures, task types, and privacy budgets. All experiments are conducted on a single NVIDIA GeForce RTX 4090 GPU.

\paragraph{Models and Tasks.}
Following prior work \citep{zhang2024dpzero,bao2025unlocking}, we conduct experiments using two representative language models from different model families: RoBERTa-large, an encoder-based model with approximately 355 million parameters \citep{liu2019roberta}, and OPT-1.3B, an autoregressive model with approximately 1.3 billion parameters \citep{zhang2022opt}. For RoBERTa-large, we evaluate sentiment classification on the binary and five-class Stanford Sentiment Treebank datasets (SST-2 and SST-5; \citealp{socher2013recursive}), natural language inference on the Stanford Natural Language Inference (SNLI; \citealp{bowman2015large}) and Multi-Genre Natural Language Inference (MNLI; \citealp{williams2018broad}) datasets, and question classification on TREC (\citealp{li2002learning}). For OPT-1.3B, we further conduct experiments on SST-2, the CommitmentBank (CB; \citealp{demarneffe2019commitmentbank,wang2019superglue}), and the Stanford Question Answering Dataset (SQuAD; \citealp{rajpurkar2016squad}). These benchmarks cover sentiment classification, natural language inference, question classification, and question answering, enabling us to assess DP-ZAO across different downstream tasks and model families.

\paragraph{Baselines.} 
We compare DP-ZAO with both private and non-private methods. The private baselines include DP-AdamW, a first-order private optimizer; DPZero, a non-adaptive private ZO method; and DP-AggZO, which aggregates multiple directional estimates to reduce clipping bias and estimation variance. The non-private baselines include first-order AdamW \citep{loshchilov2019decoupled} and memory-efficient MeZO. We also report Zero-Shot performance, which involves no task-specific fine-tuning and therefore incurs no additional privacy loss from downstream training.

\paragraph{Hyperparameters.} 
With failure probability fixed at $\delta=10^{-5}$, we conduct main experiments under privacy budgets  $\varepsilon_{\mathrm{priv}}\in\{2,6\}$ and additional experiments under stricter budgets $\varepsilon_{\mathrm{priv}}\in\{0.5,1\}$. 
At each iteration, $m$ active Transformer layers are uniformly sampled, where $m$ is selected from $\{5,10,20\}$. Following prior work~\citep{LISA2024}, parameters outside these layers, such as those in the embedding and output layers, are excluded from this sampling and always updated. 
For both DP-AggZO and DP-ZAO, we set $K=64$ (for RoBERTa-large) and $K=16$ (for OPT-1.3B) and run for $1{,}000$ iterations on each dataset. Their learning rates are selected from $\{1\times10^{-5},5\times10^{-5},1\times10^{-4}\}$, and their clipping thresholds are selected from $\{0.1,1,20,50\}$. For DPZero, we run for $10{,}000$ iterations on RoBERTa-large and $20{,}000$ iterations on OPT-1.3B. Its learning rate is selected from $\{1\times10^{-7},1\times10^{-6}\}$, and its clipping threshold is selected from $\{50,100,200\}$. Across all methods, we use $b=64$ for RoBERTa-large and $b=8$ for OPT-1.3B. All reported experimental results correspond to the best-performing hyperparameter configuration identified through the respective grid search.

\subsection{Main Results}

\paragraph{Results on RoBERTa-large.}
As shown in Table~\ref{tab:roberta_performance}, DP-ZAO achieves the best performance among all private baselines across the five downstream tasks under both privacy budgets. At $\varepsilon_{\mathrm{priv}}=6$, DP-ZAO obtains accuracies of $92.8$, $52.7$, $83.2$, $78.9$, and $95.4$ on SST-2, SST-5, SNLI, MNLI, and TREC, respectively. Compared with DP-AggZO, DP-ZAO improves performance by $0.1$, $1.2$, $0.3$, $2.8$, and $0.6$ percentage points, with the largest gain observed on MNLI.

Under the stronger privacy constraint of $\varepsilon_{\mathrm{priv}}=2$, the advantage becomes more pronounced, with improvements of $0.1$, $4.3$, $4.9$, $0.9$, and $1.8$ percentage points over DP-AggZO. In particular, DP-ZAO achieves $81.6$ on SNLI, compared with $76.7$ for DP-AggZO, $78.8$ for DPZero, and $74.6$ for DP-AdamW. The average improvement over DP-AggZO increases from $1.0$ percentage point at $\varepsilon_{\mathrm{priv}}=6$ to $2.4$ percentage points at $\varepsilon_{\mathrm{priv}}=2$, indicating that DP-ZAO maintains stronger utility as the privacy constraint becomes more stringent.

DP-ZAO also remains competitive with non-private optimization. At $\varepsilon_{\mathrm{priv}}=6$, its performance differs from AdamW by only $0.2$, $0.1$, $3.1$, $4.0$, and $0.4$ percentage points across the five tasks. Notably, on SST-5, DP-ZAO achieves $52.7$, nearly matching AdamW at $52.8$ and outperforming the non-private MeZO result of $51.2$. Overall, these results demonstrate a favorable privacy--utility trade-off for private fine-tuning of RoBERTa-large.

\begin{table}[tb]
\centering
\setlength{\tabcolsep}{2.5pt}
{\small
\begin{tabular}{llccccc} 
\toprule
\multirow[c]{2}{*}[-0.8ex]{\shortstack[l]{Privacy\\Constraint}} & \multirow{2}{*}{Algorithm} & \multicolumn{2}{c}{Sentiment} & \multicolumn{2}{c}{NLI} & Topic \\ 
\cmidrule(lr){3-4} \cmidrule(lr){5-6} \cmidrule(lr){7-7} 
& & SST-2 & SST-5 & SNLI & MNLI & TREC \\ 
\midrule
\multirow{3}{*}{Non-DP} 
& AdamW & \textbf{93.0} & \textbf{52.8} & \textbf{86.3} & \textbf{82.9} & \textbf{95.8} \\
& MeZO & 92.8 & 51.2 & 83.7 & 75.3 & 95.0 \\
& Zero-Shot & 79.0 & 35.5 & 50.4 & 49.2 & 32.0 \\
\midrule
\multirow{4}{*}{$\varepsilon_{\mathrm{priv}}=6$} 
& DP-AdamW & 91.7 & 49.9 & 80.2 & 76.4 & 92.2 \\
& DPZero & 92.7 & 49.6 & 80.7 & 73.7 & 91.0 \\
& DP-AggZO & 92.7 & 51.5 & 82.9 & 76.1 & 94.8 \\
& DP-ZAO (ours) & \textbf{92.8} & \textbf{52.7} & \textbf{83.2} & \textbf{78.9} & \textbf{95.4} \\
\midrule
\multirow{4}{*}{$\varepsilon_{\mathrm{priv}}=2$} 
& DP-AdamW & 91.5 & 47.3 & 74.6 & 73.7 & 91.4 \\
& DPZero & 92.2 & 45.5 & 78.8 & 70.7 & 90.2 \\
& DP-AggZO & 92.4 & 45.2 & 76.7 & 74.1 & 91.4 \\
& DP-ZAO (ours) & \textbf{92.5} & \textbf{49.5} & \textbf{81.6} & \textbf{75.0} & \textbf{93.2} \\
\bottomrule
\end{tabular}}
\caption{Test accuracy (\%) on RoBERTa-large. The best result is highlighted in bold.}
\label{tab:roberta_performance}
\end{table}
\paragraph{Results on OPT-1.3B.}
As shown in Table~\ref{tab:opt1.3b_all_datasets}, DP-ZAO achieves the strongest overall performance among the private ZO methods on OPT-1.3B. Under $\varepsilon_{\mathrm{priv}}=2$, DP-ZAO obtains scores of $89.9$, $66.1$, and $72.3$ on SST-2, CB, and SQuAD, respectively. Compared with DPZero, these results correspond to improvements of $3.5$, $10.7$, and $3.4$ percentage points. Compared with DP-AggZO, DP-ZAO improves SST-2 and CB by $0.9$ and $7.2$ percentage points, respectively, while matching its performance on SQuAD. The particularly large improvement on CB demonstrates the effectiveness of DP-ZAO on this challenging classification task.

At $\varepsilon_{\mathrm{priv}}=6$, DP-ZAO further achieves $91.1$, $69.6$, and $75.0$ on the three tasks, outperforming DPZero by $3.7$, $3.5$, and $2.0$ percentage points and DP-AggZO by $0.6$, $1.7$, and $0.7$ percentage points, respectively. DP-ZAO also remains competitive with non-private MeZO, outperforming it by $1.8$ points on SST-2, matching it on CB, and trailing by only $0.2$ points on SQuAD. These results demonstrate that the advantages of DP-ZAO extend beyond encoder-based models to a larger autoregressive architecture.

\begin{table}[t]
\centering
{\small
\setlength{\tabcolsep}{4.5pt}
\begin{tabular}{llccc}
\toprule
\multirow[c]{2}{*}[-0.8ex]{\shortstack[l]{Privacy\\Constraint}}
& \multirow[c]{2}{*}[-0.8ex]{Algorithm}
& \multicolumn{2}{c}{Classification}
& \multicolumn{1}{c}{Generation} \\
\cmidrule(lr){3-4}\cmidrule(lr){5-5}
& & SST-2 & CB & SQuAD \\
\midrule
\multirow{2}{*}{Non-DP}
& MeZO & \textbf{89.3} & \textbf{69.6} & \textbf{75.2} \\
& Zero-Shot & 53.4 & 37.5 & 27.0 \\
\midrule
\multirow{3}{*}{$\varepsilon_{\mathrm{priv}}=6$}
& DPZero & 87.4 & 66.1 & 73.0 \\
& DP-AggZO & 90.5 & 67.9 & 74.3 \\
& DP-ZAO (ours) & \textbf{91.1} & \textbf{69.6} & \textbf{75.0} \\
\midrule
\multirow{3}{*}{$\varepsilon_{\mathrm{priv}}=2$}
& DPZero & 86.4 & 55.4 & 68.9 \\
& DP-AggZO & 89.0 & 58.9 & \textbf{72.3} \\
& DP-ZAO (ours) & \textbf{89.9} & \textbf{66.1} & \textbf{72.3} \\

\bottomrule
\end{tabular}}
\caption{Test performance on OPT-1.3B. We report accuracy (\%)  for classification tasks and F1 score for generation tasks.}
\label{tab:opt1.3b_all_datasets}
\end{table}
\paragraph{Memory Usage.}
Table~\ref{tab:memory_usage} compares the peak GPU memory consumption of different methods. Notably, DP-ZAO uses a batch size of $64$, which is $16\times$ larger than the batch size of $4$ used by AdamW and DP-AdamW, yet it requires only $6.58$ GiB on both SST-2 and TREC. Despite processing substantially more samples per batch, DP-ZAO still reduces memory consumption by $23.2\%$ and $22.2\%$ compared with AdamW, and by $54.6\%$ and $54.2\%$ compared with DP-AdamW, respectively. Although DPZero and DP-AggZO achieve lower peak memory of about $2.8$ GiB, DP-ZAO still provides substantial memory savings over first-order optimization while delivering stronger private fine-tuning performance.

\begin{table}[t]
\centering
{\small
\setlength{\tabcolsep}{3.5pt}
\begin{tabular}{@{}lccccc@{}}
\toprule
Dataset & AdamW & DP-AdamW & DPZero & DP-AggZO & DP-ZAO \\
\midrule
SST-2 & 8.57 & 14.49 & \textbf{2.80} & \textbf{2.80} & 6.58 \\
TREC  & 8.46 & 14.37 & \textbf{2.82} & \textbf{2.82} & 6.58 \\
\bottomrule
\end{tabular}}
\caption{Peak GPU memory (GiB) on RoBERTa-large.
AdamW and DP-AdamW use batch size $4$ due to higher
memory requirements, while all ZO methods use $64$.
Lower is better.}
\label{tab:memory_usage}
\end{table}

\paragraph{Test under small privacy budgets.}
We further evaluate DP-ZAO under the stringent privacy budgets $\varepsilon_{\mathrm{priv}}\in\{0.5,1\}$. As shown in Table~\ref{tab:small_privacy_budget}, DP-ZAO achieves the best performance across all three tasks under both privacy budgets. At $\varepsilon_{\mathrm{priv}}=0.5$, it outperforms DP-AggZO by $0.1$, $0.9$, and $2.2$ percentage points on SST-2, SNLI, and TREC, respectively. At $\varepsilon_{\mathrm{priv}}=1$, the corresponding improvements are $0.3$, $2.2$, and $4.0$ percentage points. These results show that DP-ZAO consistently maintains competitive utility under stringent privacy constraints, with particularly noticeable improvements on SNLI and TREC.

\begin{table}[t]
\centering
{\small
\setlength{\tabcolsep}{4.5pt}
\begin{tabular}{llccc}
\toprule
\multirow[c]{2}{*}[-0.6ex]{\shortstack[l]{Privacy\\Constraint}}
& \multirow[c]{2}{*}{Algorithm}
& \multicolumn{3}{c}{Dataset} \\
\cmidrule(lr){3-5}
& & SST-2 & SNLI & TREC \\
\midrule

\multirow[c]{3}{*}{$\varepsilon_{\mathrm{priv}}=0.5$}
& DPZero        & 82.7          & 67.3          & 80.6            \\
& DP-AggZO      & 91.6          & 72.5          & 82.4          \\
& DP-ZAO (ours) & \textbf{91.7} & \textbf{73.4} & \textbf{84.6} \\
\midrule

\multirow[c]{3}{*}{$\varepsilon_{\mathrm{priv}}=1$}
& DPZero        & 85.8 & 75.3 & 81.4 \\
& DP-AggZO      & 91.9 & 75.9 & 85.2 \\
& DP-ZAO (ours) & \textbf{92.2} & \textbf{78.1} & \textbf{89.2} \\
\bottomrule
\end{tabular}}
\caption{Test accuracy (\%) on RoBERTa-large under small privacy budgets.}
\label{tab:small_privacy_budget}
\end{table}

\paragraph{Ablation Study.}
To evaluate the contribution of each component in DP-ZAO,
we conduct ablation experiments on SNLI using RoBERTa-large.
As shown in Table~\ref{tab:ablation}, removing layer-wise
estimation, multi-directional aggregation, and refined adaptive
moments reduces accuracy by $1.3$, $3.1$, and $2.3$ percentage
points, respectively, demonstrating the effectiveness of
each component.

\begin{table}[t]
\centering
{\small
\begin{tabular}{lcccc}
\toprule
Method & L & M & R & Acc. (\%) \\
\midrule
DP-AggZO     & $\times$ & $\checkmark$ & $\times$ & 82.9 \\
DP-ZAO w/o L & $\times$ & $\checkmark$ & $\checkmark$ & 81.9 \\
DP-ZAO w/o M & $\checkmark$ & $\times$ & $\checkmark$ & 80.1 \\
DP-ZAO w/o R & $\checkmark$ & $\checkmark$ & $\times$ & 80.9 \\
DP-ZAO       & $\checkmark$ & $\checkmark$ & $\checkmark$ & \textbf{83.2} \\
\bottomrule
\end{tabular}}
\caption{Component ablation on RoBERTa-large (SNLI,
$\varepsilon_{\mathrm{priv}}=6$).
L, M, and R denote layer-wise estimation, multi-directional
aggregation, and refined adaptive moments, respectively.
The variant w/o R uses standard Adam moments.}
\label{tab:ablation}
\end{table}

\begin{figure}[t]
    \centering
    \includegraphics[width=0.79\linewidth]{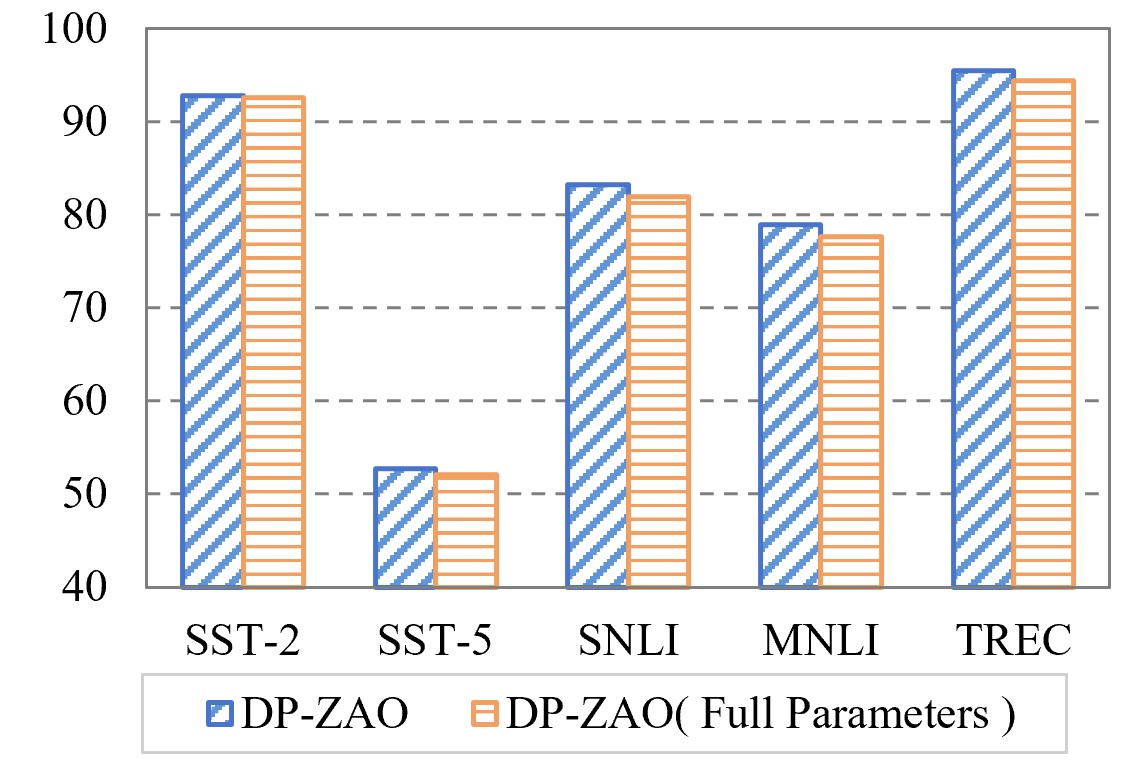}
    \caption{Comparison between DP-ZAO with layer-wise
    updates and its full-parameter variant on RoBERTa-large,
    with $\varepsilon_{\mathrm{priv}}=6$ and $\delta=10^{-5}$.}
    \label{fig:layerwise_strategy}
\end{figure}

We further evaluate the effectiveness of layer-wise updates
across different tasks. As shown in
Figure~\ref{fig:layerwise_strategy}, DP-ZAO consistently
achieves higher accuracy than its full-parameter variant,
improving SST-2, SST-5, SNLI, MNLI, and TREC by $0.3$,
$0.6$, $1.3$, $1.3$, and $1.0$ percentage points,
respectively. This indicates that updating a subset of
layers can reduce unnecessary zeroth-order estimation
noise while preserving sufficient model capacity.

\begin{figure}[t]
\centering
\includegraphics[width=0.5\linewidth]{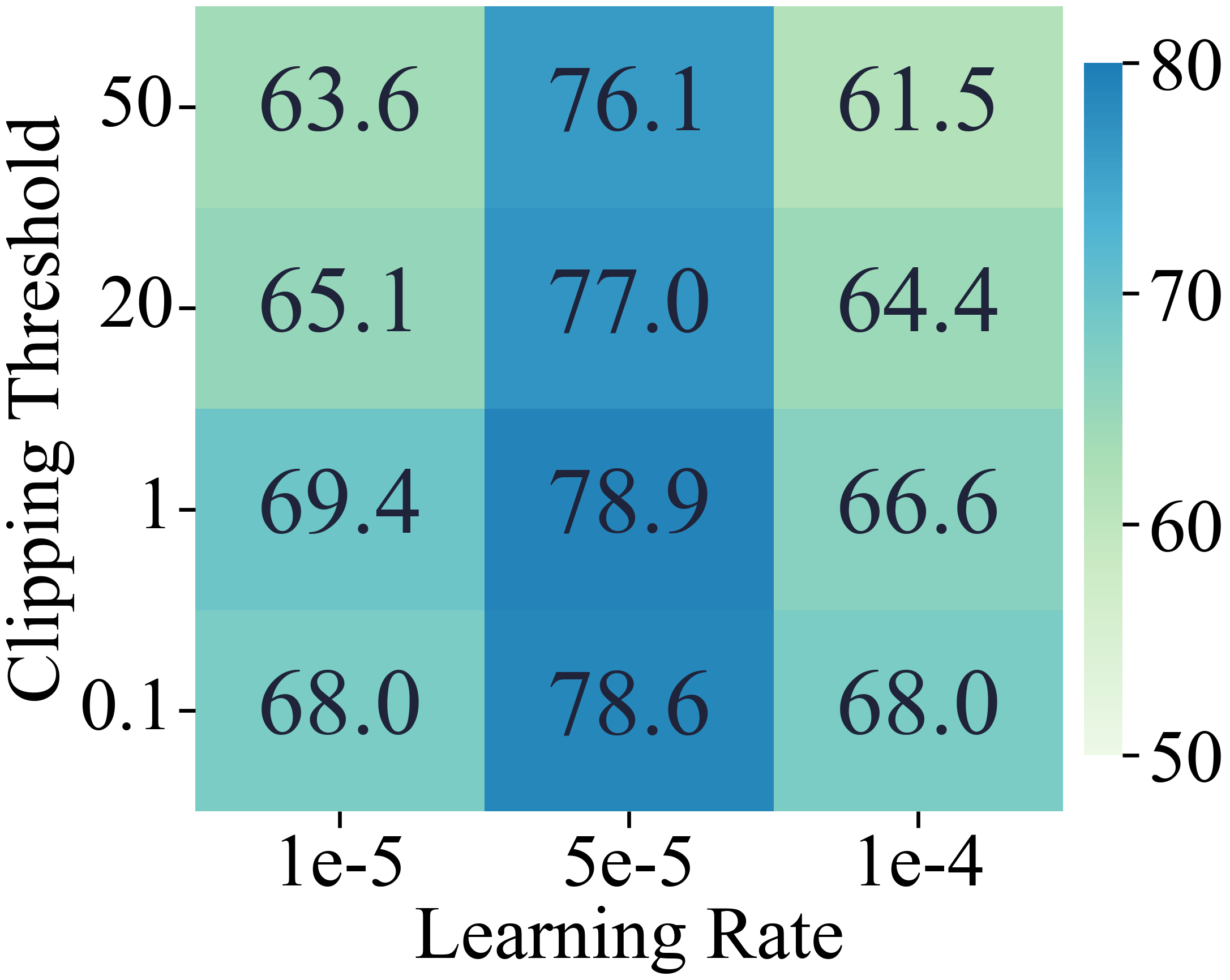}\hfill
\includegraphics[width=0.5\linewidth]{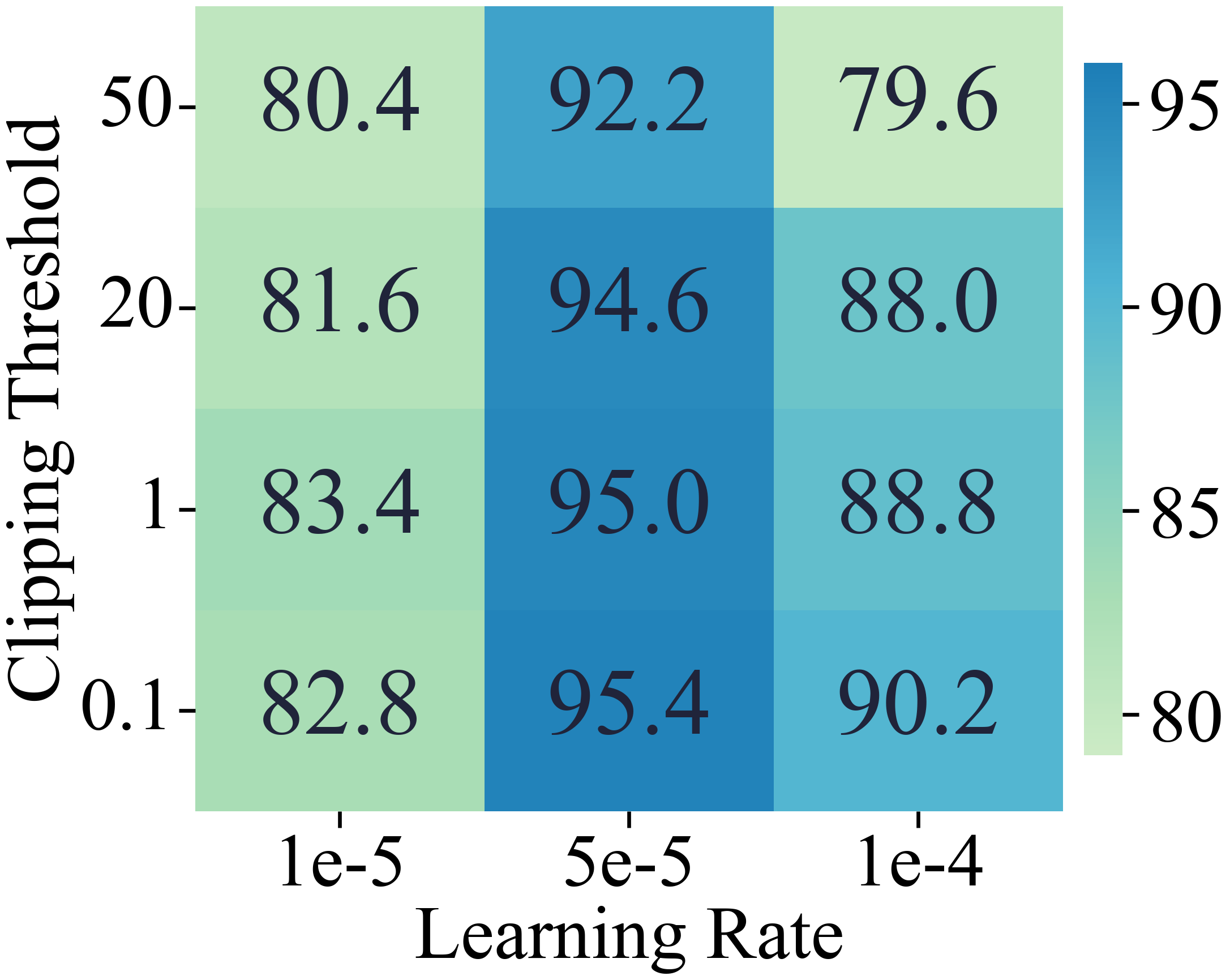}
\caption{Test accuracy (\%) of DP-ZAO on MNLI (left) and TREC (right) under different learning rates and clipping thresholds, with $\varepsilon_{\mathrm{priv}}=6$ and $\delta=10^{-5}$.}
\label{fig:hyperparameter_heatmaps}
\end{figure}

\paragraph{Impact of Parameters $\eta$ and $C$.} 
Under the privacy budget $\varepsilon_{\mathrm{priv}}=6$, we conduct a grid search on MNLI and TREC using learning rates $\eta\in\{1\times10^{-5},5\times10^{-5},1\times10^{-4}\}$ and clipping thresholds ranging from $0.1$ to $50$, with the resulting accuracies shown in Figure~\ref{fig:hyperparameter_heatmaps}. The optimal combination is task-dependent: MNLI performs best at $\eta=5\times10^{-5}$ and $C=1$, while TREC achieves its highest accuracy at $\eta=5\times10^{-5}$ and $C=0.1$. A larger $C$ preserves more magnitude information and reduces clipping bias, but also increases the variance of the injected Gaussian noise proportionally to $C^2$, which may destabilize training, particularly with a large learning rate. Conversely, an overly small $C$ suppresses Gaussian noise but causes frequent clipping and introduces estimation bias. Therefore, $\eta$ and $C$ should be tuned jointly; empirically, a relatively small clipping threshold combined with a moderately larger learning rate often provides a better privacy--utility trade-off.

\section{Conclusion}

We proposed DP-ZAO, a differentially private zeroth-order adaptive optimization method for memory-efficient private fine-tuning of LLMs. By combining variance-reduced layer-wise estimation, private multi-direction aggregation, and lazy refined adaptive moments, DP-ZAO reduces the impact of zeroth-order estimation error and Gaussian noise. Our theoretical analysis characterizes its advantages in Gaussian-noise-dominated regimes. Experiments on RoBERTa-large and OPT-1.3B demonstrate that DP-ZAO consistently improves the privacy--utility trade-off over existing private zeroth-order methods across different privacy budgets, while retaining substantially lower memory consumption than first-order private fine-tuning.

\bibliography{aaai2027}

\end{document}